\documentclass[pdflatex,iicol,sn-basic,Numbered]{sn-jnl}

\usepackage{graphicx}
\usepackage{amsmath,amssymb}
\usepackage{amsthm}
\usepackage{booktabs}
\usepackage{multirow}
\usepackage{float}
\usepackage{algorithm}
\usepackage{algpseudocode}

\theoremstyle{plain}
\newtheorem{theorem}{Theorem}[section]
\newtheorem{Theorem}{Theorem}

\newtheorem{corollary}[theorem]{Corollary}
\newtheorem{proposition}[theorem]{Proposition}

\theoremstyle{definition}

\theoremstyle{remark}

\newcommand{\excl}[1] {{\backslash \hspace{-0.3em} #1}}

\begin{document}

\title{Quantitative causal inference in terms of information flow through significance test}

\author[1]{\fnm{Kewei} \sur{Huang}}
\author*[1,2,3]{\fnm{X. San} \sur{Liang}}\email{xsliang@fudan.edu.cn}

\affil*[1]{\orgdiv{School of Data Science}, \orgname{Fudan University}, \orgaddress{\city{Shanghai}, \country{China}}}
\affil[2]{\orgdiv{Department of Atmospheric and Oceanic Sciences}, \orgname{Fudan University}, \orgaddress{\city{Shanghai}, \country{China}}}
\affil[3]{\orgdiv{Department of Artificial Intelligence}, \orgname{Southern Marine Laboratory}, \orgaddress{\city{Zhuhai}, \country{China}}}

\abstract{Causality analysis based on information flow (IF) is incomplete without a faithful significance test, as an ideally nil IF in realistic problems is more often than not nonzero by computation, and hence would lead to spurious causal inference. Here, we establish a rigorous significance test for the estimation of subspace-wise IF. The main theorem supplies a large-sample variance formula for independent stationary Gaussian pairs; for IF estimators based on a single trajectory, a practical heteroskedasticity-and-autocorrelation consistent extension is constructed for the theorem to apply. The theory has been validated in a variety of systems which are prone to spurious causal inference, and then applied to investigating squall line, one of the most destructive weather hazards which is still beyond the capabilities of weather forecasting systems. Our significance test unambiguously excludes a causal link from the ambient flow to squall line; in other words, this destructive weather system does not store its predictability in its ambient flow. This finding, which would be otherwise impossible to obtain without the significance test, is important in its implication that, in order to forecast squall line, a modeler should focus more on the subgrid process parameterization, rather than, as usual, the refining of the ambient flow simulation.}


\maketitle

\section{Introduction}
\label{sec:intro}
Causal inference is a fundamental problem across scientific disciplines. Among the data-based approaches are Granger's predictive causality test \cite{granger} built on Wiener's pioneering idea \cite{beckenbach2013modern}, Pearl's intervention-based framework\cite{Pearl2000-PEAC-2}, and many others (cf. the references in \cite{runge2019inferring}). More recently, a distinct line of work has been developed for dynamical systems; see \cite{Liang2005, Liang2014a,Liang2016} and references therein. In that framework, causality is quantified by the transfer of information, or information flow, between dynamical events or subspaces of phase space. Because the formulation is derived from first principles, it yields a quantitative notion of causality \cite{Liang2016} that has already found applications in climate science \cite{Stips2016,Doquier2022}, geography \cite{Hagan2019}, artificial intelligence \cite{Tyrovolas2023}, economics \cite{Lu2023}, quantum mechanics \cite{Yi2022}, to name several.

Within this framework, however, a severe gap remains. Though an information flow rate, say $T_{j\to i}$, quantitatively gives the strength of the causal relation in question, or, alternatively, a zero information flow implies a nil causality, in real problems more often than not $T_{j\to i}$ by computation may not be exactly zero even in the absence of causality. As will be seen in the panel-data examples in \S5.1, by the magnitude of $T_{j\to i}$ alone one may arrive at a false causal inference. What is lacking is a significance test. 

In \cite{Liang2014a,Liang2021b}, a rudimentary approach was proposed for the component-wise significance test; we will see soon that, for certain problems, that test may still yield spurious causality, because of the ignorance of the sampling uncertainty in the covariance term of the resulting information flow formula. Moreover, in many applications the object of interest is not an isolated pairwise link but the causal effect from one group of variables to another, as in the multiscale geophysical systems we will be examining toward the end of this study, and other high-dimensional settings where variables are naturally organized into subspaces. A component-wise significance test is therefore insufficient; what is needed is a statistically justified subspace-wise test. 

In the following, we first briefly review the information-flow framework and the existing estimator, and then present our results. The resulting test is validated with several problems prone to spurious causal inference, and then applied to the study of a realistic problem, namely, the formation and maintenance of squall line, a devastating meteorological process that is still beyond the capabilities of the state-of-the-art atmospheric forecasting systems. As we will be seeing soon that, our significance test unambiguously excludes a causal link from the background circulation to the squall line; that is to say, this kind of devastating process cannot be born from an ambient flow. There is hence no storage of predictability within the more predictable large-scale circulation. This is very important for the design of the forecasting systems for this kind of disastrous processes: subgrid process parameterization may be more important than the simulation of large-scale circulation. 

\noindent {\bf Notation.} In this paper, regular symbols (e.g. $N$, $x$, $y$) denote scalars or random variables, bold lowercase letters (e.g.	 $\mathbf{x}$, $\mathbf{y}$) denote column vectors or random vectors, and bold uppercase letters (e.g. $\mathbf{X}$, $\mathbf{Y}$) denote matrices or random matrices.

\section{A review of the Liang-Kleeman information flow}
Consider a continuous-time stochastic system for the state vector $\mathbf{x} = (x_1, x_2, \dots, x_n)^\top$:
\begin{equation}
	d\mathbf{x} =  \mathbf{F} \left( {t;\mathbf{x}}\right) {dt} +  \mathbf{B} \left( {t;\mathbf{x}}\right) d\mathbf{w},
\end{equation}
where $\mathbf{F}$ is an $n$-dimensional vector, $\mathbf{B}$ is an $n \times m$ matrix, and $\mathbf{w}$ is an $m$-vector of standard Wiener processes. For convenience, let \(\mathbf{x}_{\alpha_i}\) denote the subspace spanned by \(\{x_k : k \in \alpha_i\}\), where \(\alpha_i\) is a set of variable indices. In this convention, \(\mathbf{x}\) without subscripts may also denote the full state space, as well as state vector, when no ambiguity arises. Then the information flow from subspace $\mathbf{x}_{\alpha_j}$ to $\mathbf{x}_{\alpha_i}$ is given by \cite{Liang2016,Liang2021c}


\begin{equation}
\label{IF_sub}
\begin{aligned}
T_{{\alpha_j} \rightarrow {\alpha_i}} &=-\sum_{k=1}^r \int_{\mathbb{R}^{n}}\rho_{\alpha_j|\alpha_i} \frac{\partial F_k \rho_{\excl{\alpha_j}}}{\partial x_k} d \mathbf{x} \\
&\quad+\frac{1}{2} \sum_{k=1}^r \sum_{l=1}^r  \int_{\mathbb{R}^{n}}\rho_{\alpha_j|\alpha_i} \frac{\partial^2 g_{kl} \rho_{\excl{\alpha_j}}}{\partial x_k \partial x_l} d \mathbf{x},
\end{aligned}
\end{equation}
where $\rho_{\alpha_j|\alpha_i}$ is the conditional density of $\mathbf{x}_{\alpha_j}$ given $\mathbf{x}_{\alpha_i}$, and $g_{kl}=\sum_{\ell=1}^m b_{k\ell}b_{l\ell}$. We build upon and further develop the notation established in the seminal work of Liang and Kleeman on information flow \cite{Liang2005}. Specifically, we denote the exclusion of the variable set indexed by \(\alpha_i\) using the symbol \(\excl{\alpha_i}\); hence $\rho_{\excl{\alpha_i}}$ means the probability density function of $\mathbf{x}$ with $x_k, k\in\alpha_i$, integrated out.

For data-based applications, a standard starting point is the linear model with additive Gaussian noise \cite{Liang2014a}. Following \cite{Liang2021c}, let $\mathbf{F} = \mathbf{A}\mathbf{x} + \mathbf{f}$, where \(\mathbf{f} = \left(f_1,f_2,\dots,f_n\right)^{\top}\) is a constant vector and \(\mathbf{A} = [a_{ij}]_{n\times n}\) and \(\mathbf{B} = [b_{ij}]_{n\times m}\) are constant matrices:
\begin{equation}
\label{dynamical_system}
	d\mathbf{x} = \left( \mathbf{A}\mathbf{x} + \mathbf{f} \right) {dt} + \mathbf{B} d\mathbf{w}.
\end{equation}
If $\mathbf{x}$ is Gaussian initially, then it remains Gaussian for all later times \cite{Liang2016}. For an asymptotically stable stochastic linear system, the state $\mathbf{x}(t)$ converges to an invariant normal distribution $\mathcal{N}(\boldsymbol{\mu},\boldsymbol{\Sigma})$, where $\boldsymbol{\Sigma}=[\sigma_{ij}]_{n\times n}$ is the population covariance matrix of $\mathbf{x}$. For any index set $\alpha_i$, the population covariance matrix of the random vector $\mathbf{x}_{\alpha_i}$ is denoted by $\boldsymbol{\Sigma}_{\alpha_i\alpha_i}$.

Without loss of generality, assume the index set $\{1,2,\dots, n\}$ is partitioned into ordered subsets $\{\alpha_i\}_{i=1}^{{K}}$. Specifically, if $i < j$, then every index in $\alpha_i$ precedes every index in $\alpha_j$. This induces the block-diagonal matrix obtained from $\boldsymbol{\Sigma}$ by retaining the within-subspace covariance blocks and setting the off-diagonal blocks to zero:

\[
\boldsymbol{\Sigma}' = \begin{bmatrix}
\boldsymbol{\Sigma}_{\alpha_1\alpha_1} & \mathbf{0} & \mathbf{0} & \mathbf{0} \\
\mathbf{0} & \boldsymbol{\Sigma}_{\alpha_2\alpha_2} & \mathbf{0} & \mathbf{0} \\
\mathbf{0} & \mathbf{0} & \ddots & \mathbf{0} \\
\mathbf{0} & \mathbf{0} & \mathbf{0} & \boldsymbol{\Sigma}_{\alpha_{{K}}\alpha_{{K}}}
\end{bmatrix}.
\]
Denote its inverse by \( \boldsymbol{\Sigma}'' = [\sigma_{ij}'']_{n\times n} \); that is, $\boldsymbol{\Sigma}'' = (\boldsymbol{\Sigma}')^{-1}$. Then, as shown in \cite{Liang2021c}, the information-flow rate is
\begin{equation}
\label{IF_linear}
\begin{aligned}
T_{{\alpha_j} \rightarrow {\alpha_i}}&=\sum_{p\in {\alpha_i}}\Biggl[\sum_{q\in {\alpha_i}} \sigma_{pq}{''}\\
&\qquad\times \Bigl(\sum_{k\in \alpha_i\cup \alpha_j} a_{p k} \sigma_{k q}\Bigr)-a_{p p}\Biggr],
\end{aligned}
\end{equation} 
where $\sigma_{pq}''$ is the $(p,q)$-th entry of $\boldsymbol{\Sigma}''$.

For inference from data, we use the discrete-time approximation of Eq.~\eqref{dynamical_system}. With a sufficiently small time step $\Delta t$, the Euler--Maruyama scheme yields
\begin{equation}
\label{dynamical_system_discrete}
\frac{\Delta \mathbf{x}}{\Delta t} = \mathbf{A} \mathbf{x} + \mathbf{f} + \mathbf{B}\boldsymbol{\epsilon}.
\end{equation}
By the increment property of the Wiener process, $\boldsymbol{\epsilon} := \frac{\Delta \mathbf{w}}{\Delta t}$ is mean-zero Gaussian with covariance $\mathbf{I}_m/\Delta t$.

Suppose we observe $N$ independent realizations $\{(\mathbf{x}^{(j)}(t), \mathbf{x}^{(j)}(t+\Delta t))\}_{j=1}^{N}$ generated according to Eq.~\eqref{dynamical_system_discrete}, with $\mathbf{x}^{(j)}(t) \sim \mathcal{N}(\boldsymbol{\mu}, \boldsymbol{\Sigma})$ and i.i.d.\ Gaussian noise vectors satisfying $\boldsymbol{\epsilon}^{(j)} \sim \mathcal{N}(\mathbf{0}, \mathbf{I}_m/\Delta t)$. For each variable $x_i$, let $\mathbf{x}_i(t) = (x_i^{(1)}(t),x_i^{(2)}(t),\dots,x_i^{(N)}(t))^{\top}$ collect its observed values across the $N$ realizations, and form the observation matrix $\mathbf{X}(t) = (\mathbf{x}_1(t),\mathbf{x}_2(t),\dots \mathbf{x}_n(t))^{\top}$. When no ambiguity arises, we simply write $\mathbf{X}(t)$ as $\mathbf{X}$. Its sample covariance matrix is $\mathbf{C} = \left[C_{ij}\right] _{n\times n}$, with $N$, rather than $N-1$, as the denominator, consistent with the maximum likelihood formulation.

We then estimate Eq.~\eqref{IF_linear}. In the component-wise case, where both the source and target subspaces are singletons, the maximum likelihood estimator takes the widely used form \cite{Liang2014a}:

\begin{equation}
\label{IF_linear_est}
	\widehat{T}_{j \to i} := \widehat{T}_{\alpha_j \to \alpha_i} = \frac{C_{ij}}{C_{ii}}\hat{a}_{ij},
\end{equation}  
where \( \hat{a}_{ij} \) is the least-squares estimator of \( a_{ij} \). For large \( N \), \( \widehat{T}_{j \to i} \) is approximately normally distributed about its true value, with variance
\begin{equation}
\label{IF_variance}	
\text{Var}\left(\widehat{T}_{j \to i}\right) = \left(\frac{C_{ij}}{C_{ii}}\right)^2 \hat{\sigma}_{a_{ij}}^2,
\end{equation} 

where the variance of $\hat{a}_{ij}$, denoted by \( \hat{\sigma}_{a_{ij}}^2 \), is estimated by
\[
\hat{\sigma}_{a_{ij}}^2 = {  \hat{\sigma}_{\epsilon_i}^2 \left[(\mathbf{X}\mathbf{X}^{\top})^{-1}\right]_{jj} }.
\]  
This is the familiar variance formula for a regression coefficient in ordinary least-squares regression. Here $\hat{\sigma}_{\epsilon_i}^2$ denotes the residual variance of the \( i \)-th response equation and is estimated by
\begin{equation}
\label{error_estimate}
	\hat{\sigma}_{\epsilon_i}^2 = \frac{1}{N-n-1} \| \Delta \mathbf{x}_i/\Delta t - \hat{\mathbf{A}}_i \mathbf{X} - \hat{f}_i \mathbf{1}_{N}^{\top} \|^2.
\end{equation}
In the formula, $\hat{\mathbf{A}}_i$ denotes the $i$-th row of the estimated matrix $\hat{\mathbf{A}}$, $\hat{f}_i$ is the estimated bias term, and $\mathbf{1}_{N}$ denotes a column vector of ones with $N$ elements.

\section{Significance test for the Liang-Kleeman information flow} 
\label{sec:test}
We study the distribution of $\widehat{T}_{\alpha_j \to \alpha_i}$ under the null hypothesis $\mathbf{H_0}: T_{\alpha_j \to \alpha_i}=0$, namely, that there is no information flow from subspace $\alpha_j$ to subspace $\alpha_i$. Let \(\mathbf{x}_{\alpha_i}\) denote the subspace spanned by the components of $\mathbf{x}$ indexed by $\alpha_i$; for brevity, we also refer to it simply as subspace $\alpha_i$. Without loss of generality, we need only consider $\widehat{T}_{\alpha_2 \to \alpha_1}$.

For the linear stochastic dynamical system in Eq.~\eqref{dynamical_system}, the information flow from subspace $\alpha_2$ to $\alpha_1$ is given by \cite{Liang2021c}
\begin{equation}
\label{IF_sub_linear_no_simplify}
\begin{aligned}
T_{{\alpha_{2}} \rightarrow {\alpha_{1}}}&=\sum_{i\in\alpha_1}\Biggl[\sum_{j\in\alpha_1} \sigma_{i j}''\\
&\qquad\times \Bigl(\sum_{k\in\alpha_1\cup\alpha_2} a_{i k} \sigma_{k j}\Bigr)-a_{i i}\Biggr].
\end{aligned}
\end{equation}
To streamline the significance-test derivation, we first simplify Eq.~\eqref{IF_sub_linear_no_simplify}. Without loss of generality, set \(\alpha_1 = \{1, 2, \dots, r\}\) and \(\alpha_2 = \{r+1, r+2, \dots, r+s\}\), since relabelling the indices does not change the linear dynamical system.
\begin{equation}
\label{IF_sub_linear}
\begin{aligned}
T_{{\alpha_{2}} \rightarrow {\alpha_{1}}}&=\sum_{i=1}^r\Biggl[\sum_{j=1}^r \sigma_{i j}''\times \Bigl(\sum_{k=1}^{{r+s}} a_{i k} \sigma_{k j}\Bigr)-a_{i i}\Biggr]\\
&=\sum_{i=1}^r\Biggl[\sum_{j=1}^r \sigma_{i j}''\times \Bigl(\sum_{k=r+1}^{r+s} a_{i k} \sigma_{k j}\Bigr)\Biggr].
\end{aligned}
\end{equation}
The equality holds because the contribution from $k \in \alpha_1$ vanishes. 
Specifically, for each fixed $i \in \alpha_1$,
$$
\sum_{k=1}^r a_{ik} \sum_{j=1}^r \sigma_{ij}'' \sigma_{kj}
= \sum_{k=1}^r a_{ik}\,\delta_{ik}
= a_{ii},
$$
where we used the identity $\sum_{j=1}^r \sigma_{ij}''\sigma_{kj} = \delta_{ik}$,
which follows from $(\boldsymbol{\Sigma}_{\alpha_1\alpha_1}'')
(\boldsymbol{\Sigma}_{\alpha_1\alpha_1}) = \mathbf{I}_r$
(that is, $\boldsymbol{\Sigma}_{\alpha_1\alpha_1}''$ is the inverse of
$\boldsymbol{\Sigma}_{\alpha_1\alpha_1}$).
Summing over $i$ and subtracting the $-a_{ii}$ term in
Eq.~\eqref{IF_sub_linear_no_simplify},
$$
\begin{aligned}
&\sum_{i=1}^r\biggl[\sum_{j=1}^r\sigma_{ij}''\bigl(
\sum_{k=1}^r a_{ik}\sigma_{kj}\bigr) - a_{ii}\biggr]\\
&\qquad= \sum_{i=1}^r\biggl[a_{ii} - a_{ii}\biggr] = 0,
\end{aligned}
$$
so the $k\in\alpha_1$ block contributes zero and only the $k\in\alpha_2$ block remains. Hence
\begin{equation}
\label{IF_linear_sub}
T_{{\alpha}_{2}\to {\alpha}_{1}} = \mathrm{tr}(\mathbf{A}_{{\alpha}_{1}{\alpha}_{2}}\boldsymbol{\Sigma}_{{\alpha}_{2}{\alpha}_{1}}{\left(\boldsymbol{\Sigma}_{{\alpha}_{1}{\alpha}_{1}}\right)^{-1}}).
	\end{equation} 
	Here \( \mathrm{tr}(\cdot) \) denotes the matrix trace, \(\boldsymbol{\Sigma}\) is the covariance matrix, and \(\boldsymbol{\Sigma}_{{\alpha}_{1}{\alpha}_{2}}\) denotes the submatrix with row index set \(\alpha_{1}\) and column index set \(\alpha_{2}\); \(\mathbf{A}_{\alpha_1 \alpha_2}\) is defined analogously. When \( \alpha_1 = \{1\} \) and \( \alpha_2 = \{2\} \), the expression reduces to \( T_{2\to 1} = a_{12} \frac{\sigma_{12}}{\sigma_{11}} \).
	
To derive the asymptotic distribution of the subspace-wise information flow estimator, we characterize the joint uncertainty in both the regression coefficient matrix $\hat{\mathbf{A}}_{\alpha_1\alpha_2}$ and the sample covariance ratio $\mathbf{C}_{\alpha_2\alpha_1}\mathbf{C}_{\alpha_1\alpha_1}^{-1}$. The required matrix-variate definitions are collected in Online Resource~1.

\begin{Theorem}
\label{thm1}
    Consider the linear stochastic system in Eq.~\eqref{dynamical_system_discrete},
    where $\boldsymbol{\Sigma} = [\sigma_{ij}]_{n\times n}$ is the covariance matrix
    of $\mathbf{x}(t)$ and $\mathbf{A}=[a_{ij}]_{n \times n}$, $\mathbf{B} = [b_{ij}]_{n \times m}$ are the system matrices.
    Suppose we observe $N$ independent realizations
    $\{(\mathbf{x}^{(k)}(t), \mathbf{x}^{(k)}(t+\Delta t))\}_{k=1}^{N}$,
    generated according to Eq.~\eqref{dynamical_system_discrete}, with
    $\mathbf{x}^{(k)}(t) \sim \mathcal{N}(\boldsymbol{\mu}, \boldsymbol{\Sigma})$ and i.i.d.\ Gaussian noise vectors
    satisfying $\boldsymbol{\epsilon}^{(k)} \sim \mathcal{N}(\mathbf{0}, \mathbf{I}_m/\Delta t)$, so that $\mathbf{B}\boldsymbol{\epsilon}^{(k)} \sim \mathcal{N}(\mathbf{0}, \mathbf{G}/\Delta t)$.
    Collect these observations in the matrix $\mathbf{X}$. The estimator of the information flow from subspace $\alpha_j$ to subspace $\alpha_i$,
    $\widehat{T}_{\alpha_j \to \alpha_i} = \mathrm{tr}(\hat{\mathbf{A}}_{{\alpha}_{i}{\alpha}_{j}}\mathbf{C}_{{\alpha}_{j}{\alpha}_{i}}{\left(\mathbf{C}_{{\alpha}_{i}{\alpha}_{i}}\right)^{-1}}), $
    asymptotically follows a normal distribution
    \[
\sqrt{N}\left(\widehat{T}_{\alpha_j \to \alpha_i}-T_{\alpha_j \to \alpha_i}\right) \stackrel{d}{\rightarrow} \mathcal{N}\left(0, \sigma_{\alpha_j \to \alpha_i}^2\right),
\]
where
\[
T_{\alpha_j \to \alpha_i}
= \mathrm{tr}\!\left(\mathbf{A}_{{\alpha}_{i}{\alpha}_{j}}
\boldsymbol{\Sigma}_{{\alpha}_{j}{\alpha}_{i}}
\boldsymbol{\Sigma}_{{\alpha}_{i}{\alpha}_{i}}^{-1}\right),
\]
and
\[
\begin{aligned}
\sigma_{\alpha_j \to \alpha_i}^2
=\;& \mathrm{tr}\!\left(
\mathbf{A}_{\alpha_i\alpha_j}^{\top}
\boldsymbol{\Sigma}_{\alpha_i\alpha_i}^{-1}
\mathbf{A}_{{\alpha_i\alpha_j}}
\boldsymbol{\Sigma}_{\alpha_j\alpha_j\cdot\alpha_i}
\right) \\
&+\mathrm{tr}\!\Bigl(
(\boldsymbol{\Sigma}_{\alpha_i\alpha_j}^{\top}
\boldsymbol{\Sigma}_{\alpha_i\alpha_i}^{-1})^{\top}
(\boldsymbol{\Sigma}^{-1})_{\alpha_j\alpha_j}\\
&\qquad{}\times 
(\boldsymbol{\Sigma}_{\alpha_i\alpha_j}^{\top}
\boldsymbol{\Sigma}_{\alpha_i\alpha_i}^{-1})
\frac{\mathbf{G}_{\alpha_i\alpha_i}}{\Delta t}
\Bigr),
\end{aligned}
\]
and the submatrix \( \mathbf{G}_{\alpha_i\alpha_i} \) of \( \mathbf{G} = \mathbf{B}\mathbf{B}^{\top} \) is obtained by selecting the rows and columns indexed by \( \alpha_i \). The result holds as \( N \to \infty \) with fixed $\Delta t$.
\end{Theorem}

Under the linear-Gaussian setting considered here, $\widehat{T}_{\alpha_j \to \alpha_i}$ is an unbiased estimator of $T_{\alpha_j \to \alpha_i}$. Theorem~\ref{thm1} covers independent Gaussian pairs; Section~\ref{sec:estimation-pipeline} extends the variance calculation to a single stationary trajectory via HAC.

\begin{proof}[Proof of Theorem~\ref{thm1}]
The detailed proof of Theorem~\ref{thm1} is provided in Section~2 of Online Resource~1.
\end{proof}

\begin{corollary}[Component-wise Information Flow]
\label{cor1}
In the special case $\alpha_i=\{i\}$ and $\alpha_j=\{j\}$, corresponding to the component-wise information flow $\widehat{T}_{j \to i} = \frac{C_{ij}}{C_{ii}}\hat{a}_{ij}$, Theorem~\ref{thm1} reduces to
\[
\begin{aligned}
&\sqrt{N}\left(\widehat{T}_{j \to i}-\frac{\sigma_{ij}}{\sigma_{ii}}a_{ij}\right) \\
&\quad\stackrel{d}{\rightarrow} \mathcal{N}\Biggl(0,  \frac{{\sigma_{jj\cdot i}  }}{\sigma_{ii}}a_{ij}^2 + \frac{\sigma_{ij}^2}{\sigma_{ii}^2} {\frac{g_{ii}}{\Delta t}}{(\boldsymbol{\Sigma}^{-1})_{jj}}  \Biggr),
\end{aligned}
\]
where $g_{ii} = \sum_k b_{ik}^2$ and $\sigma_{jj\cdot i} = \sigma_{jj} - \sigma_{ji}\sigma_{ii}^{-1}\sigma_{ij}$.
\end{corollary}

The large-sample variance estimator for the component-wise case is
\begin{equation}
\label{IF_variance_m}
	\hat{\sigma}^2_{j \to i} = \frac{1}{N} \left( \frac{C_{jj\cdot i}}{C_{ii}} \hat{a}_{ij}^2 + \frac{C_{ij}^2}{C_{ii}^2} \frac{ {{\hat{\sigma}_{\epsilon_i}^2}}}{C_{jj\cdot\excl{j}}} \right),
\end{equation}
where ${\hat{\sigma}_{\epsilon_i}^2}$ is the residual variance estimator for the $i$-th response variable in the linear equation system~\eqref{dynamical_system_discrete}. Compared to the rudimentary variance estimator in Eq.~\eqref{IF_variance}, Eq.~\eqref{IF_variance_m} introduces an additional term $\frac{C_{jj\cdot i}}{C_{ii}} \frac{\hat{a}_{ij}^2}{N}$, which accounts for the uncertainty arising from the sampled covariance. This correction helps reduce spurious causal findings caused by variance underestimation. We do not consider the case where $a_{ij}$ and $\sigma_{ij}$ are simultaneously zero, because this is a nonregular case in which the asymptotic variance degenerates and a separate analysis would be required.

The large-sample variance for the general subspace-wise case is estimated by
\begin{equation}
\label{IF_variance_subspace}
\begin{aligned}
&\hat{\sigma}^2_{\alpha_j \to \alpha_i}
= \frac{1}{N} \Bigl(
\mathrm{tr}\!\Bigl(\hat{\mathbf{A}}_{\alpha_i\alpha_j}^\top \mathbf{C}_{\alpha_i\alpha_i}^{-1}\times \hat{\mathbf{A}}_{{\alpha_i\alpha_j}}\mathbf{C}_{\alpha_j\alpha_j\cdot\alpha_i}\Bigr)
\\
&+\mathrm{tr}\!\Bigl((\mathbf{C}_{\alpha_i\alpha_j}^{\top}\mathbf{C}_{\alpha_i\alpha_i}^{-1})^{\top} (\mathbf{C}^{-1})_{\alpha_j\alpha_j} (\mathbf{C}_{\alpha_i\alpha_j}^{\top}\mathbf{C}_{\alpha_i\alpha_i}^{-1})\widehat{\mathbf{S}}_{\boldsymbol{\epsilon}_{\alpha_i}}\Bigr)\Bigr).
\end{aligned}
\end{equation}
Here \(\widehat{\mathbf{S}}_{\boldsymbol{\epsilon}_{\alpha_i}}\) denotes the estimated covariance matrix of the regression errors for the response block \(\mathbf{x}_{\alpha_i}\):
\begin{equation}
\label{error_cov_subspace}
\begin{aligned}
\widehat{\mathbf{S}}_{\boldsymbol{\epsilon}_{\alpha_i}} &= \frac{1}{N-n-1}\Bigl({\Delta \mathbf{X}}_{\alpha_i}/\Delta t -\hat{\mathbf{A}}_{\alpha_i}{\mathbf{X}} - \hat{\mathbf{f}}_{\alpha_i}\mathbf{1}_{N}^{\top}\Bigr)\\
&\quad\times\Bigl({\Delta \mathbf{X}}_{\alpha_i}/\Delta t -\hat{\mathbf{A}}_{\alpha_i}{\mathbf{X}} - \hat{\mathbf{f}}_{\alpha_i}\mathbf{1}_{N}^{\top}\Bigr)^{\top},
\end{aligned}
\end{equation}
where $\hat{\mathbf{A}}_{\alpha_i}$ collects the rows of $\hat{\mathbf{A}}$ indexed by $\alpha_i$. Accordingly, the corresponding two-sided level-{$\theta$} test rejects $\mathbf{H_0}$ whenever

\[
\left|\widehat{T}_{\alpha_j \to \alpha_i}\right| > z_{1-\theta/2}\, \hat{\sigma}_{\alpha_j \to \alpha_i}.
\]
Here \( z_{1-\theta/2} \) denotes the \(1-\theta/2\) quantile of the standard normal distribution. Equivalently, we do not reject \(\mathbf{H_0}\) when zero lies in the symmetric interval
\[
\begin{aligned}
&\bigl[ \widehat{T}_{\alpha_j \to \alpha_i} - z_{1-\theta/2}\hat{\sigma}_{\alpha_j \to \alpha_i}, \widehat{T}_{\alpha_j \to \alpha_i} + z_{1-\theta/2}\hat{\sigma}_{\alpha_j \to \alpha_i} \bigr].
\end{aligned}
\]

\section{Extension to time series via score-sequence HAC correction}
\label{sec:estimation-pipeline}

Theorem~\ref{thm1} covers $N$ independent Gaussian pairs, the natural regime for panel data or ensemble runs. In many applications, however, one observes a single stationary trajectory from a stable dynamical system. In that case, the point estimator $\widehat{T}_{\alpha_j \to \alpha_i}$ remains unchanged, but the covariance-driven variance term must account for serial dependence. The time-series extension below should therefore be interpreted as a targeted long-run-variance correction for the covariance-ratio component of the information-flow estimator. Under a correctly specified linear Euler model, the regression innovation is a martingale difference relative to the lagged state, so the leading regression-coefficient contribution is still governed by the contemporaneous residual covariance conditional on the design. By contrast, the covariance-ratio component is a sample average of functions of the serially correlated state and therefore requires a long-run variance correction.

Rather than estimating a high-dimensional HAC covariance matrix for the raw covariance blocks, we project the perturbation onto a scalar score sequence and estimate its long-run variance with a univariate Bartlett-kernel HAC estimator under standard stationarity, moment, weak-dependence, and bandwidth conditions. As in the panel-data benchmark, we keep the regression-residual contribution from Eq.~\eqref{IF_variance_subspace} unchanged and modify only the covariance-driven term.

The next propositions isolate the covariance-ratio perturbation in the i.i.d.\ benchmark and then carry that same perturbation into the dependent setting.

In the panel-data regime, the plug-in estimator
$\widehat{T}_{\alpha_j \to \alpha_i}
=\mathrm{tr}(\hat{\mathbf{A}}_{\alpha_i\alpha_j}\mathbf{C}_{\alpha_j\alpha_i}\mathbf{C}_{\alpha_i\alpha_i}^{-1})$
is consistent for $T_{\alpha_j \to \alpha_i}
=\mathrm{tr}(\mathbf{A}_{\alpha_i\alpha_j}\boldsymbol{\Sigma}_{\alpha_j\alpha_i}\boldsymbol{\Sigma}_{\alpha_i\alpha_i}^{-1}),$
and its large-sample variance is estimated by Eq.~\eqref{IF_variance_subspace}, with the residual covariance estimated by Eq.~\eqref{error_cov_subspace}. Then the covariance-driven perturbation in the proof of Theorem~\ref{thm1} is
\[
\delta_P=\mathrm{tr}(\mathbf{A}_{\alpha_i\alpha_j}\,\delta\mathbf{P}),
\qquad
\delta\mathbf{P}=\mathbf{P}-\mathbf{P}_0,
\]
where $\mathbf{P}=\mathbf{C}_{\alpha_j\alpha_i}\mathbf{C}_{\alpha_i\alpha_i}^{-1},\mathbf{P}_0=\boldsymbol{\Sigma}_{\alpha_j\alpha_i}\boldsymbol{\Sigma}_{\alpha_i\alpha_i}^{-1}.$
The ratio map may be linearized in the usual way:
\[
\delta\mathbf{P}
=\bigl(\delta\mathbf{C}_{\alpha_j\alpha_i}-\mathbf{P}_0\,\delta\mathbf{C}_{\alpha_i\alpha_i}\bigr)\boldsymbol{\Sigma}_{\alpha_i\alpha_i}^{-1}+o_p(N^{-1/2}),
\]
with $\delta\mathbf{C}_{ab}=\mathbf{C}_{ab}-\boldsymbol{\Sigma}_{ab}$. Since
\[
\delta\mathbf{C}_{ab}
=\frac{1}{N}\sum_{t=1}^N\bigl(\mathbf{x}_{\alpha_a}(t)\mathbf{x}_{\alpha_b}(t)^\top-\boldsymbol{\Sigma}_{\alpha_a\alpha_b}\bigr),
\]
substituting this expansion into $\delta_P$ and using linearity of the trace gives an asymptotic linear representation in terms of a scalar influence sequence:
\begin{equation}
\label{eq:score_sequence_population}
\begin{aligned}
\xi_t
&=\mathrm{tr}\Bigl(\mathbf{A}_{\alpha_i\alpha_j}\bigl[\mathbf{x}_{\alpha_j}(t)\mathbf{x}_{\alpha_i}(t)^\top-\boldsymbol{\Sigma}_{\alpha_j\alpha_i}\\
&\qquad{}-\mathbf{P}_0(\mathbf{x}_{\alpha_i}(t)\mathbf{x}_{\alpha_i}(t)^\top-\boldsymbol{\Sigma}_{\alpha_i\alpha_i})\bigr]\boldsymbol{\Sigma}_{\alpha_i\alpha_i}^{-1}\Bigr).
\end{aligned}
\end{equation}

\begin{proposition}[Asymptotic score-sequence representation]
\label{prop:score-decomp}
Fix a subspace pair $(\alpha_i,\alpha_j)$ and suppose the assumptions of Theorem~\ref{thm1} hold. Let $\xi_t$ be defined by Eq.~\eqref{eq:score_sequence_population}. Then
\[
\delta_P
=\frac{1}{N}\sum_{t=1}^N \xi_t + o_p(N^{-1/2}).
\]
Moreover, under independent Gaussian sampling, the sequence $\{\xi_t\}$ is i.i.d.\ with mean zero.
\end{proposition}

A proof is provided in Online Resource~1. Proposition~\ref{prop:score-decomp} shows that the high-dimensional covariance-ratio perturbation collapses to a scalar sequence, which makes the HAC correction practical because one can estimate the long-run variance of the resulting scalar sequence directly.

For implementation we replace the unknown population quantities in Eq.~\eqref{eq:score_sequence_population} by their sample analogues. Writing  $\mathbf{z}_{\alpha_j}(t)=\mathbf{x}_{\alpha_j}(t)-\mathbf{P}\mathbf{x}_{\alpha_i}(t),$
we define the feasible score sequence
\begin{equation}
\label{eq:score_sequence_compact}
s_t
=\mathbf{x}_{\alpha_i}(t)^\top\mathbf{C}_{\alpha_i\alpha_i}^{-1}\hat{\mathbf{A}}_{\alpha_i\alpha_j}\mathbf{z}_{\alpha_j}(t).
\end{equation}
This is the quantity computed in practice. Because it is scalar for any pair of subspaces, its long-run variance can be estimated with a standard univariate Bartlett-kernel HAC estimator.

Because $\hat{\mathbf{A}}_{\alpha_i\alpha_j}\xrightarrow{p}\mathbf{A}_{\alpha_i\alpha_j}$ and $\mathbf{C}\xrightarrow{p}\boldsymbol{\Sigma}$, the feasible score $s_t$ converges termwise to $\xi_t$. In the i.i.d.\ case this yields $\mathrm{Var}(s_t)\xrightarrow{p}\mathrm{Var}(\xi_t)$, as formalized by Proposition~\ref{prop:score-equiv}. For dependent time series, HAC based on $\{s_t\}$ is a practical large-sample extension under the usual weak-dependence, moment, and bandwidth conditions.

\begin{proposition}[i.i.d. variance equivalence]
\label{prop:score-equiv}
Under the assumptions of Theorem~\ref{thm1}, the population score sequence $\{\xi_t\}$ satisfies
\[
\mathrm{Var}(\xi_t)
=\mathrm{tr}\bigl(\mathbf{A}_{\alpha_i\alpha_j}^\top\boldsymbol{\Sigma}_{\alpha_i\alpha_i}^{-1}\mathbf{A}_{\alpha_i\alpha_j}\,\boldsymbol{\Sigma}_{\alpha_j\alpha_j\cdot\alpha_i}\bigr).
\]
Consequently,
\[
N\,\mathrm{Var}(\delta_P)
=\mathrm{Var}(\xi_t)+o(1),
\]
so the covariance-driven contribution in Theorem~\ref{thm1} is exactly the i.i.d.\ variance of the score sequence.
\end{proposition}

A proof of Proposition~\ref{prop:score-equiv} is given in Online Resource~1. Together, the two propositions justify replacing the i.i.d.\ covariance-driven variance by a HAC estimate of the score-sequence long-run variance. Let
\[
\hat{\sigma}^{2}_{\alpha_j\to\alpha_i,\mathrm{panel}}
=\frac{1}{N}(\widehat{V}_{\mathrm{cov}}+\widehat{V}_{\mathrm{reg}})
\]
denote the feasible version of Eq.~\eqref{IF_variance_subspace}, where $\widehat{V}_{\mathrm{cov}}$ is the covariance-driven trace term and $\widehat{V}_{\mathrm{reg}}$ is the regression-residual term. For a single stationary trajectory we replace $N^{-1}\widehat{V}_{\mathrm{cov}}$ by the HAC estimate of the long-run variance of the feasible score sequence $\{s_t\}$ from Eq.~\eqref{eq:score_sequence_compact}, and keep the regression-residual contribution unchanged. The resulting practical variance estimator is
\begin{equation}
\label{eq:if_variance_hac}
\hat{\sigma}^{2}_{\alpha_j\to\alpha_i,\mathrm{ts}}
=\frac{1}{N}(\widehat{V}_{\mathrm{cov}}^{\mathrm{HAC}}+\widehat{V}_{\mathrm{reg}}).
\end{equation}
The score sequence $\{s_t\}$ links the panel-data benchmark to the time-series correction by collapsing the high-dimensional covariance perturbation into a scalar. For the Bartlett kernel with bandwidth $M$, the HAC estimator is
\begin{equation}
\label{eq:hac_formula}
\begin{aligned}
\widehat{V}_{\mathrm{cov}}^{\mathrm{HAC}}
&= \hat{\gamma}_0 + 2\sum_{l=1}^{M}\left(1-\frac{l}{M+1}\right)\hat{\gamma}_l,\\
\hat{\gamma}_l &= \frac{1}{{N-l}}\sum_{t=l+1}^{N}(s_t - \bar{s})(s_{t-l} - \bar{s}),
\end{aligned}
\end{equation}
where $\bar{s}=N^{-1}\sum_{t=1}^{N}s_t$. Under independence, $\widehat{V}_{\mathrm{cov}}^{\mathrm{HAC}}$ reduces to the usual i.i.d.\ variance estimator, so Eq.~\eqref{eq:if_variance_hac} is compatible with the panel-data benchmark. We use a Bartlett-kernel HAC estimator \cite{NeweyWest1987} with an Andrews (1991)-style data-adaptive bandwidth selected by plug-in AR(1) dependence estimation \cite{Andrews1991}.
\begin{algorithm*}[t]
\caption{Subspace-wise significance test}
\label{alg:subspace_test}
\begin{algorithmic}[1]
\State \textbf{Input:} either $N$ independent Gaussian pairs $\{(\mathbf{x}^{(k)}(t),\mathbf{x}^{(k)}(t+\Delta t))\}_{k=1}^{N}$ or one stationary trajectory $\{\mathbf{x}(t)\}_{t=1}^{N+1}$; $\Delta t$; index sets $(\alpha_i,\alpha_j)$; level {$\theta$}
\State Construct the increment matrix $\Delta\mathbf{X}/\Delta t$ and the lagged state matrix 
\State Estimate $\hat{\mathbf{A}}$ and $\hat{\mathbf{f}}$ by least squares from Eq.~\eqref{dynamical_system_discrete}
\State Compute the sample covariance matrix $\mathbf{C}$ and the blocks entering $\widehat{T}_{\alpha_j \to \alpha_i}$
\State Compute $\widehat{T}_{\alpha_j \to \alpha_i}=\mathrm{tr}(\hat{\mathbf{A}}_{\alpha_i\alpha_j}\mathbf{C}_{\alpha_j\alpha_i}\mathbf{C}_{\alpha_i\alpha_i}^{-1})$
\If{data are independent Gaussian pairs}
    \State Compute $\hat{\sigma}_{\alpha_j \to \alpha_i}$ from Eq.~\eqref{IF_variance_subspace} and Eq.~\eqref{error_cov_subspace}
\Else
    \State Compute $\widehat{V}_{\mathrm{reg}}$ from the second trace term of Eq.~\eqref{IF_variance_subspace}
    \State For each subspace pair $(\alpha_i,\alpha_j)$, compute $\mathbf{P}=\mathbf{C}_{\alpha_j\alpha_i}\mathbf{C}_{\alpha_i\alpha_i}^{-1}$ and the feasible score sequence $s_t=\mathbf{x}_{\alpha_i}(t)^\top\mathbf{C}_{\alpha_i\alpha_i}^{-1}\hat{\mathbf{A}}_{\alpha_i\alpha_j}(\mathbf{x}_{\alpha_j}(t)-\mathbf{P}\mathbf{x}_{\alpha_i}(t))$ as in Eq.~\eqref{eq:score_sequence_compact}
    \State Estimate $\widehat{V}_{\mathrm{cov}}^{\mathrm{HAC}}$ from $\{s_t\}$ via Eq.~\eqref{eq:hac_formula}
    \State Set $\hat{\sigma}^{2}_{\alpha_j \to \alpha_i}=N^{-1}\widehat{V}_{\mathrm{cov}}^{\mathrm{HAC}}+N^{-1}\widehat{V}_{\mathrm{reg}}$ as in Eq.~\eqref{eq:if_variance_hac}
\EndIf
\State Compute $Z_{\alpha_j \to \alpha_i}=\widehat{T}_{\alpha_j \to \alpha_i}/\hat{\sigma}_{\alpha_j \to \alpha_i}$
\If{$|Z_{\alpha_j \to \alpha_i}|>z_{1-{\theta}/2}$}
    \State Reject $\mathbf{H_0}:T_{\alpha_j \to \alpha_i}=0$
\Else
    \State Do not reject $\mathbf{H_0}$
\EndIf
\end{algorithmic}
\end{algorithm*}

\section{Simulation Studies}
\label{sec:simulation}
We now evaluate the significance test of Algorithm~\ref{alg:subspace_test} numerically.  The information-flow estimator is described in Eq.~\eqref{IF_linear_sub} throughout; what differs across procedures is the standard error entering the test statistic---the theoretical variance formula of Theorem~\ref{thm1}, its score-sequence HAC extension in Eq.~\eqref{eq:if_variance_hac}, and the rudimentary formula in Eq.~\eqref{IF_variance} as the baseline.  The simulations evaluate performance under two distinct sampling schemes: Section~\ref{sec:component-wise} considers an idealized setting where the data satisfy the independent-pair sampling assumptions of the theoretical variance formula. In contrast, Section~\ref{sec:hac-exp2} moves beyond these assumptions to examine a practical scenario with discrete observations sampled from a single dependent trajectory, driven by the exact Gaussian transition of the continuous-time system in Eq.~\eqref{dynamical_system}.

Throughout the simulations, a null link satisfies $T_{\alpha_j\to\alpha_i}=0$, whereas a non-null link satisfies $T_{\alpha_j\to\alpha_i}\ne0$.  For null links, the empirical Type~I error rate (empirical size) is the fraction of repetitions that reject the two-sided null at the stated nominal level.  Empirical confidence-interval coverage is the fraction of nominal confidence intervals that contain the true information-flow value.  For non-null links, empirical power is the fraction of repetitions that reject the null, and the empirical Type~II error rate is the fraction that fail to reject it.  A procedure is calibrated when its empirical Type~I error rate and confidence-interval coverage are close to their nominal targets.  When a reference standard error $\sigma_{\mathrm{ref}}$ is available, the relative error of the estimate $\widehat\sigma$ is $|\widehat\sigma-\sigma_{\mathrm{ref}}|/\sigma_{\mathrm{ref}}$.  The reported HAC bandwidth is the selected bandwidth $M$ in Eq.~\eqref{eq:hac_formula} and is included as a dependence diagnostic rather than as an additional accuracy criterion.

\subsection{Panel-Data Benchmarks}
\label{sec:component-wise}

\subsubsection{A Simple Two-Dimensional System}
\label{sec:2d}

We first give a panel-data illustration as a special case of Eq.~\eqref{dynamical_system_discrete}. We set dimension $n=2$, $\Delta t=1$, $\mathbf{A}=-\frac12\mathbf{I}_2$, $\mathbf{f}=\mathbf{0}$, $\mathbf{B}=\mathbf{I}_2$, and $\boldsymbol{\Sigma}=\frac43\mathbf{I}_2$, where $\mathbf{I}_2$ is the $2\times2$ identity matrix. That is,

\begin{equation}
\label{eq:2d_panel_dgp}
\begin{aligned}
\mathbf{x}^{(k)}(0)&\sim\mathcal{N}(\mathbf{0},\boldsymbol{\Sigma}),
\\
\mathbf{x}^{(k)}(1)&=\frac12\mathbf{x}^{(k)}(0)+\boldsymbol{\epsilon}^{(k)},
\\
\boldsymbol{\epsilon}^{(k)}&\stackrel{\mathrm{iid}}{\sim}\mathcal{N}(\mathbf{0},\mathbf{I}_2), \quad k=1,...,N.
\end{aligned}
\end{equation}

We generate a panel of $N = 100$ independent units observed over two time points.
The off-diagonal entries of $\mathbf{A}$ are zero, so the population information flows in both directions $T_{1\to 2}$ and $T_{2\to 1}$ are zero. For a fixed illustrative realization (random seed $3$), $\widehat T_{1\to2}=-3.20\times10^{-3}$. The standard error from the proposed method is $1.61\times10^{-2}$, giving $|Z|=0.199$ and a two-sided $p$-value of $0.843$, whereas the standard error from the rudimentary method is $1.59\times10^{-3}$, giving $|Z|=2.01$ and $p=0.044$. Thus the rudimentary method rejects the true null in this realization, while the proposed method does not. This is precisely the kind of false positive that motivates the variance correction. The example illustrates an important principle in causal inference: correctly identifying the absence of causality---that is, controlling Type I error---is crucial, because false positives can lead to misleading conclusions.

\subsubsection{Panel-Data Benchmark: the Rudimentary Method versus the Proposed Method}
\label{sec:comparison}
We next evaluate the repeated-sampling calibration over independently generated stable six-dimensional linear-Gaussian systems. We use Eq.~\eqref{dynamical_system_discrete} with $n=6$ and $\Delta t=1$; within each system, $\mathbf{A}$, $\mathbf{B}$, $\mathbf{f}$, and $\boldsymbol{\Sigma}$ are fixed, while the panel units $k=1,\ldots,N$ are independent. (More details are referred to Online Resource~1.)

Here, we consider two types of dynamical systems, both leading to zero information flows: the structural-null system, in which selected off-diagonal coefficients are set to zero ($a_{ij}=0$), and the covariance-null system, in which selected pairs may retain nonzero coupling ($a_{ij}\ne0$) but have zero source–target covariance ($\sigma_{ij}=0$). In the following experiments, we generate 50 stable 6-dimensional systems incorporating both null mechanisms.

\begin{figure*}[tp]
\centering
\includegraphics[width=\textwidth,height=.73\textheight,keepaspectratio]{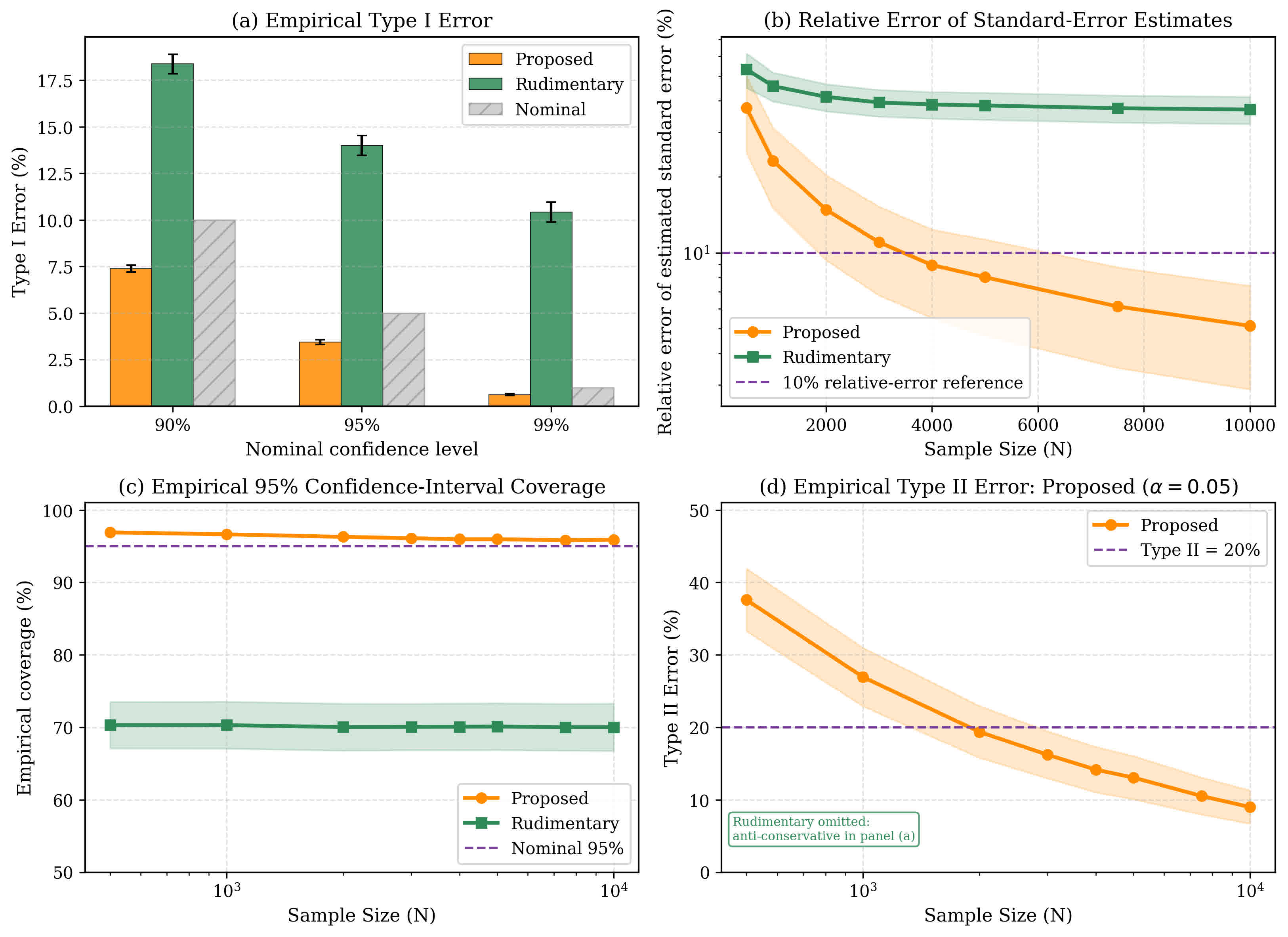}
\caption{Panel-data benchmark over 50 generated 6-dimensional systems with null links of structural-null or covariance-null type, sampled as independent Gaussian two-time-point panels. (a) Empirical Type~I error rate for null links at nominal confidence levels 90\%, 95\%, and 99\%, using $N=5{,}000$ and 100 datasets per system; hatched bars show the corresponding nominal Type~I error rates. (b) Mean relative error of the estimated standard error, using the analytical standard error as reference, over $N\in\{500,1000,2000,3000,4000,5000,7500,10000\}$, using 50 datasets per system; the dashed line marks a 10\% reference. (c) Empirical coverage of nominal 95\% confidence intervals for the true information-flow values over the same sample sizes, using 80 datasets per system; the dashed line marks the nominal 95\% coverage. (d) Empirical Type~II error rate, equivalently one minus empirical power, for the Proposed method only, evaluated at fixed two-sided $\alpha=0.05$ on links with true $T_{j\to i}\ne0$, using 80 datasets per system; the dashed line is a 20\% reference.}
\label{fig:validation}
\end{figure*}

Figure~\ref{fig:validation} shows that the proposed method tracks the nominal Type~I error targets across the three confidence levels: its empirical rates are about 7.4\%, 3.4\%, and 0.6\% at nominal confidence levels 90\%, 95\%, and 99\%, respectively, corresponding to nominal Type~I error rates of 10\%, 5\%, and 1\%. The rudimentary method is anti-conservative at all three levels, with false-positive rates of about 18.4\%, 14.0\%, and 10.4\%, respectively. Empirical coverage of nominal 95\% confidence intervals is likewise much closer to target for the proposed method, and its standard-error estimates track the analytical benchmark more accurately.

We also extend the experiments to the subspace-wise setting and obtain similar results. These experiments, including comparisons against analytical ground truth and bootstrap, are reported in Online Resource~1.

\subsection{From Panel Data to Time Series}
\label{sec:hac-exp2}
This subsection addresses the practical extension question: once we work with a single stationary trajectory, how much calibration is lost if serial dependence is ignored, and how much of that loss is recovered by the score-sequence HAC correction? 

For the time-series experiments, we generate a stable continuous-time system as in Eq.~\eqref{dynamical_system}, with $\mathbf{f}=\mathbf{0}$, and simulate its exact Gaussian transition on the observation grid using the Van Loan method. The resulting data are discrete observations from a single dependent trajectory partitioned into $K$ subspaces. 

Our goal is to test the null hypothesis $T_{\alpha_j\to\alpha_i}=0$, using either the no-HAC procedure, which applies the independent-pair variance estimator while ignoring serial dependence, or the HAC procedure, which replaces the covariance-driven variance term by the score-sequence HAC correction in Eq.~\eqref{eq:hac_formula}.

\subsubsection{HAC Performance under Increasing Sampling Density}
For the sampling-density experiment, we set the dimension to $n=6$ and consider $K=3$ ordered 2-dimensional subspaces. We generate 100 systems and 10 trajectories per system, and compare the no-HAC procedure with the score-sequence HAC correction. Empirical Type~I error rates, empirical coverage of nominal 95\% confidence intervals, and empirical power are averaged over the corresponding links, trajectories, and systems. 

\begin{figure*}[tp]
\centering
\includegraphics[width=\textwidth,height=.73\textheight,keepaspectratio]{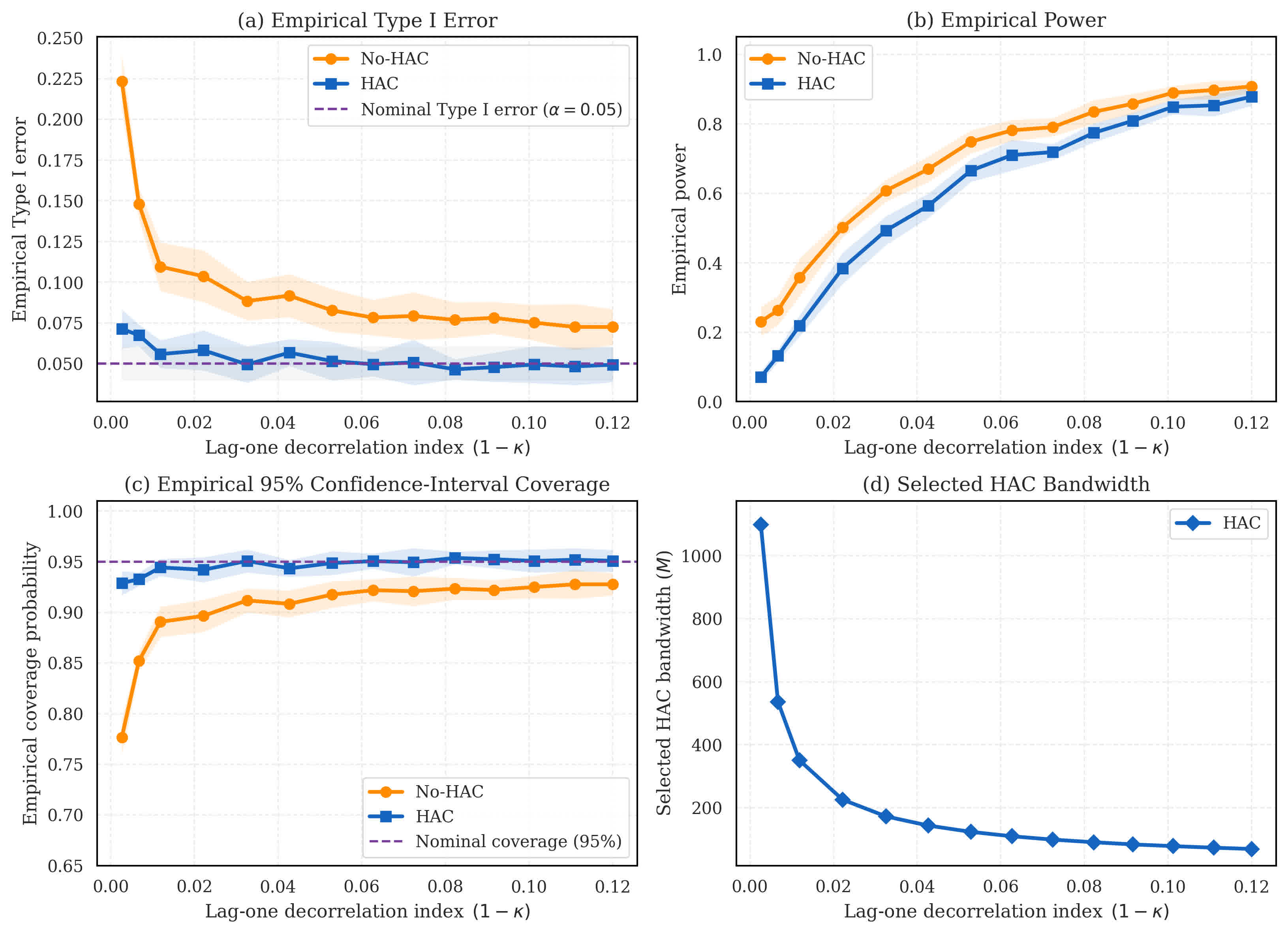}
\caption{Single-trajectory experiment with $N=3{,}000$ retained states. We use 100 generated $n=6$ systems with three size-two subspaces and 10 trajectories per system at each of 14 values of $\Delta t$ ($0.001$, $0.005$, and $0.01$ to $0.12$ in steps of $0.01$). The horizontal coordinate is the lag-one decorrelation index $1-\kappa$, where $\kappa$ is the mean lag-one correlation of the three subspace-mean series. Panels report the empirical Type~I error rate for null links, empirical power for non-null links, empirical coverage of nominal 95\% confidence intervals for null links, and the selected HAC bandwidth $M$. HAC and no-HAC share the same point estimates.}
\label{fig:hac_fancy_plot}
\end{figure*}

We further define the subspace-mean series $\bar{x}_{\alpha_q,t}=|\alpha_q|^{-1}\sum_{i\in\alpha_q}x_{i,t}$ and the mean lag-one correlation
\(
\kappa=K^{-1}\sum_{q=1}^{K}\operatorname{Corr}(\bar{x}_{\alpha_q,t},\bar{x}_{\alpha_q,t+1}).
\)
The horizontal coordinate $1-\kappa$ is a lag-one decorrelation index: larger values correspond to weaker lag-one serial dependence. Figure~\ref{fig:hac_fancy_plot} compares the no-HAC independent-pair variance estimator with the score-sequence HAC correction. The difference is most striking in empirical Type~I error and confidence-interval coverage.

In the densest sampling case ($\Delta t=0.001$), the no-HAC test rejects 22.3\% of true nulls, whereas HAC reduces this to 7.1\%. Across the full sweep, the no-HAC empirical Type~I error rate ranges from 7.2\% to 22.3\%, while HAC stays within 4.6\%--7.1\%, much closer to the nominal 5\% level. The corresponding empirical coverage of the nominal 95\% null intervals rises from as low as 78\% under no-HAC to 92.9\%--95.4\% under HAC.

\subsubsection{Time-Series Robustness Across Dimension and Subspace Resolution}
\label{sec:hac-exp3}

The final experiment tests whether the HAC still performs well as dimension and partition resolution change. We use $\Delta t\in\{0.02,0.04,0.06\}$, 100 generated systems, and 10 trajectories per system. In the dimension sweep, we vary $n\in\{6,8,10,12,14,16,18\}$ with $K=3$ subspaces. In the partition sweep, we fix $n=12$ and vary $K\in\{2,3,4,5\}$ using the same rule. For each combination of $\Delta t$ with $n$ or $K$, we compare the empirical Type~I error rate and the empirical coverage of nominal 95\% confidence intervals for null links.

\begin{figure*}[tp]
\centering
\includegraphics[width=\textwidth,height=.73\textheight,keepaspectratio]{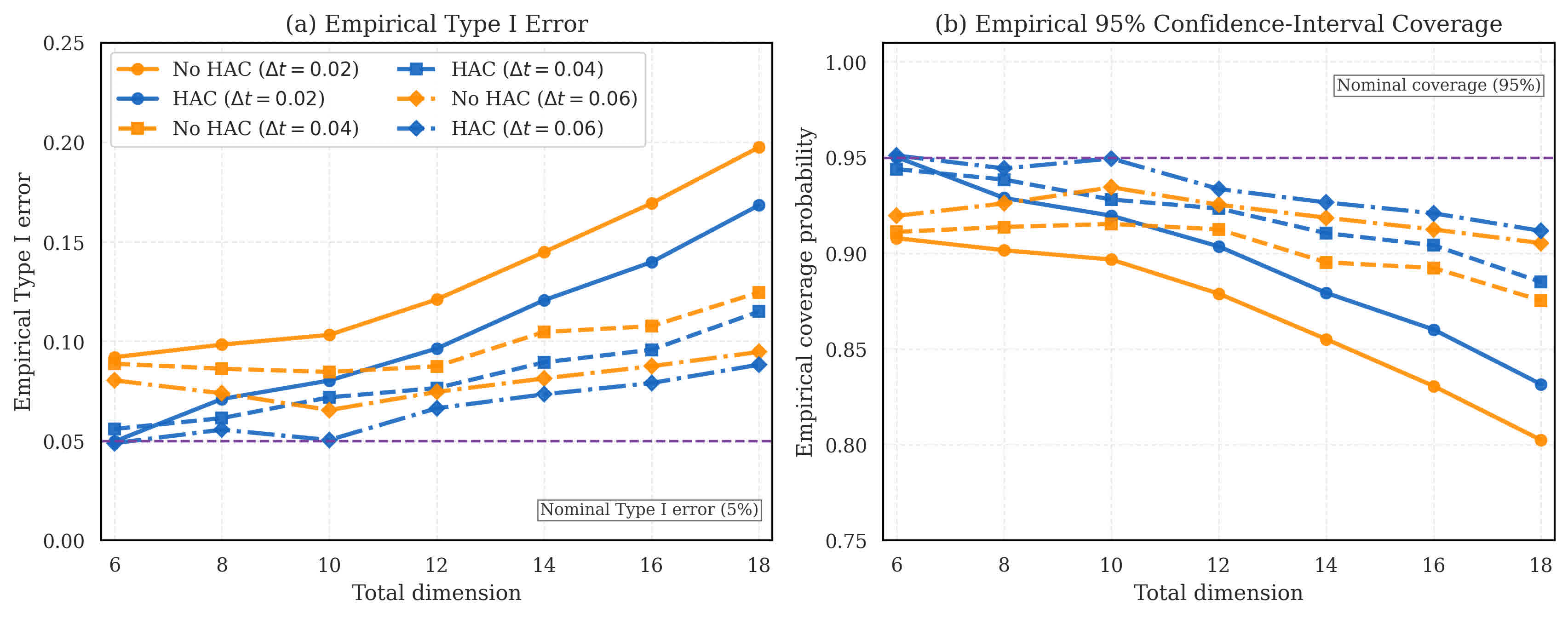}
\caption{Time-series calibration across total dimension. We use $N=3{,}000$ retained states, three balanced consecutive subspaces, $n\in\{6,8,10,12,14,16,18\}$, and $\Delta t\in\{0.02,0.04,0.06\}$. Each displayed value aggregates 100 systems and 10 trajectories per system. Panels report the empirical Type~I error rate for null links and empirical coverage of nominal 95\% confidence intervals for null links; HAC and no-HAC use identical point estimates.}
\label{fig:exp3_dimension_sweep}
\end{figure*}

Figure~\ref{fig:exp3_dimension_sweep} reports the dimension experiments. Across all $\Delta t$ settings, larger dimensions are generally more difficult, leading to worse calibration for both procedures, and the no-HAC independent-pair approximation is anti-conservative throughout. Although some non-monotone variation appears at smaller dimensions for $\Delta t=0.04$ and $0.06$, the overall degradation at larger dimensions holds consistently. At the strongest serial-dependence setting $\Delta t=0.02$, the no-HAC empirical Type~I error rate increases from 9.2\% at $n=6$ to 19.8\% at $n=18$, while the corresponding empirical coverage of nominal 95\% confidence intervals decreases from 90.8\% to 80.2\%. Replacing only the covariance-driven variance term by the score-sequence HAC long-run variance estimate improves calibration at every dimension: the empirical Type~I error rate is reduced to 4.9\%--16.8\%, and empirical coverage spans 83.2\%--95.1\%. The same ordering persists at $\Delta t=0.04$ and $0.06$. Thus, although high-dimensional dependent systems remain difficult, the HAC correction consistently attenuates size distortion and moves coverage toward the nominal 95\% target.

\begin{figure*}[tp]
\centering
\includegraphics[width=\textwidth,height=.73\textheight,keepaspectratio]{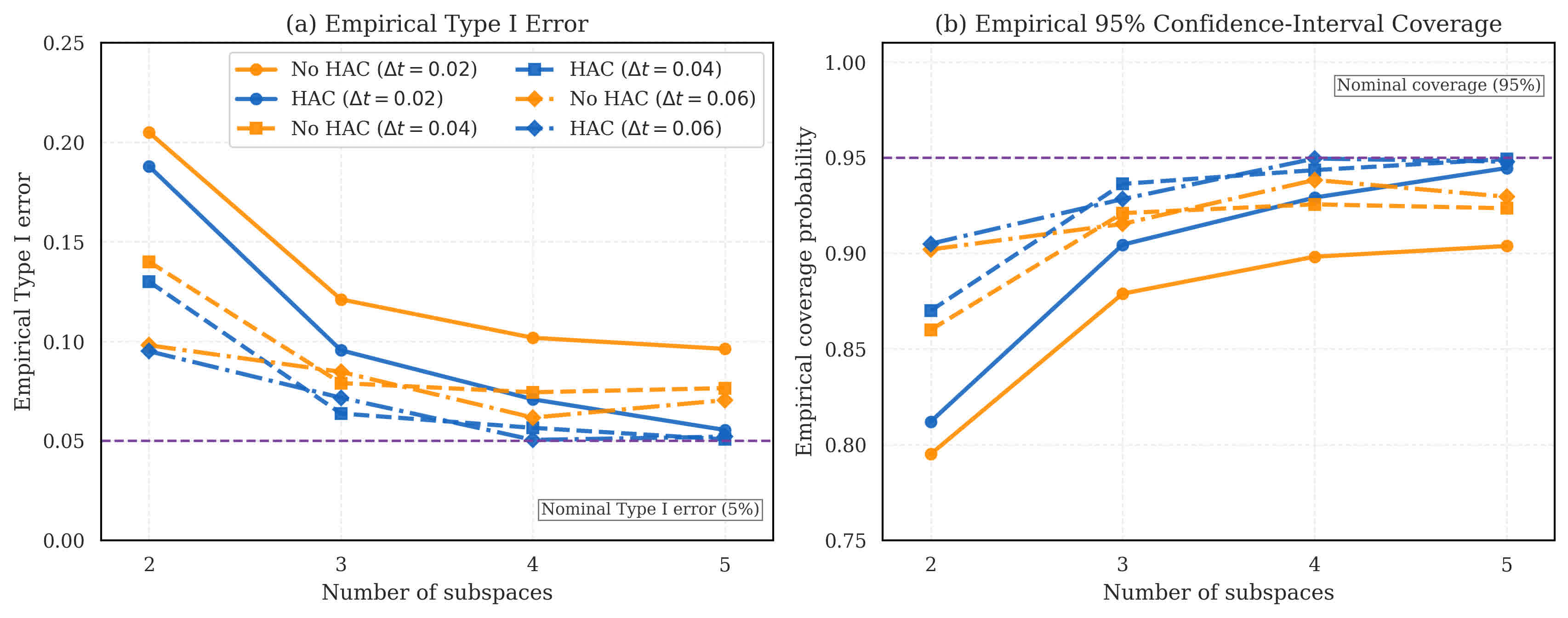}
\caption{Time-series calibration across partition resolution. We fix $n=12$ and use $K\in\{2,3,4,5\}$ balanced consecutive subspaces, $N=3{,}000$ retained states, and $\Delta t\in\{0.02,0.04,0.06\}$. Each displayed value aggregates 100 systems and 10 trajectories per system. Panels report the empirical Type~I error rate for null links and empirical coverage of nominal 95\% confidence intervals for null links; HAC and no-HAC use identical point estimates.}
\label{fig:exp3_subspace_sweep}
\end{figure*}

Figure~\ref{fig:exp3_subspace_sweep} reports the subspace-resolution experiments at fixed total dimension. HAC yields smaller empirical Type~I error rates and larger empirical confidence-interval coverage for every reported partition. At $\Delta t=0.02$, the no-HAC empirical Type~I error rate decreases from 20.5\% with two subspaces to 9.6\% with five, and HAC lowers it further, from 18.8\% to 5.5\%; the empirical coverage of the nominal 95\% null intervals rises accordingly, from 79.5\%--90.4\% to 81.2\%--94.5\%. The same ranking persists at $\Delta t=0.04$ and $0.06$. The two-subspace configuration is the most difficult design for both procedures and is better viewed as a boundary case. Over the more typical 3--5 subspace range, HAC materially reduces size inflation and improves coverage toward nominal levels.

The nonlinear model-misspecification check is reported as the final experiment in Online Resource~1. It provides supplementary evidence that the proposed variance construction can reduce false positives relative to the rudimentary alternative under substantial misspecification.

\section{Real-World Application: Multiscale Information Flow in a
   Squall Line}
\label{sec:real-data}
Squall lines are rapidly evolving, quasi-linear mesoscale convective systems and rank among the most destructive weather hazards, producing damaging straight-line winds, intense rainfall, and flash flooding \cite{Houze2004,Schumacher2020,Hu2021}. They are still much unknown in dynamics and beyond the capabilities of weather forecasting systems. Here we apply the Liang information flow, together with the subspace-wise significance test developed in previous sections, to the 4 March 2018 squall line that rapidly swept over the whole southern China \cite{Guo2022}, whose damaging winds affected a wide area of, say, Jiangxi Province, causing 14 fatalities and the collapse of more than 400 houses \cite{Sheng2019,Zhang2019Jiangxi}. 

The squall line processes are intrinsically multiscale: the large-scale ambient flow, through environmental shear and cold-pool structure, conditions the mesoscale organization of the line; the mesoscale circulation in turn regulates where convective-scale cells are triggered and decay; and the aggregated convective activity feeds back onto the mesoscale structure itself \cite{Rotunno1988,Weisman2004,Houze2018}. Understanding such a mesoscale system therefore calls for a causal analysis across scales, and the difficulty of establishing such cross-scale causality is a major source of their poor predictability \cite{Parsons2019}.

Guo and Liang \cite{Guo2022} analyzed this event using multiscale energetics and found a canonical-energy route from the large-scale ambient flow through the small, convective motions to the mesoscale squall-line structure at the leading edge, with a reversed route at the trailing edge. Energetics, however, describe the redistribution of kinetic energy; they do not by themselves establish causality between scales. Liang's information flow provides precisely such a causal characterization \cite{Liang2021c}: it quantifies the rate at which one subspace of a dynamical system drives the entropy evolution of another. Attaching a causal interpretation to an estimated subspace-wise flow then requires assessing whether it is statistically distinguishable from zero, which is exactly the role of the subspace-wise significance test developed in this study. We therefore apply the proposed test to the three scale bands of this squall line.

We use the same five atmospheric variables and scale decomposition as \cite{Guo2022}. The state contains the zonal, meridional, and vertical wind components, temperature, and geopotential. Then the multiscale window transform (MWT) decomposes the total field into a large-scale ambient-flow band ($L$), a mesoscale squall-line band ($M$), and a small-scale convective band ($S$), giving the three subspaces $\alpha_L$, $\alpha_M$, and $\alpha_S$. Within each sliding window $I_m$, we retain fixed numbers of leading modes, $(d_L,d_M,d_S)=(4,6,8)$. The significance test is then applied window by window. Within every window $I_m$, the system spanned by the retained modal states is treated as approximately closed and finite-dimensional, and is modeled as a stable linear-Gaussian stationary process over that window. Then the subspace-wise information flows $T_{\alpha_j\to\alpha_i}$ among the three scale bands are estimated by Eq.~\eqref{IF_linear_sub}, and the uncertainty of each estimate is quantified by the score-sequence HAC variance estimator in Eq.~\eqref{eq:if_variance_hac} with its data-adaptive bandwidth. 

\begin{figure*}[tp]
\centering
\includegraphics[width=\textwidth,height=.73\textheight,keepaspectratio]{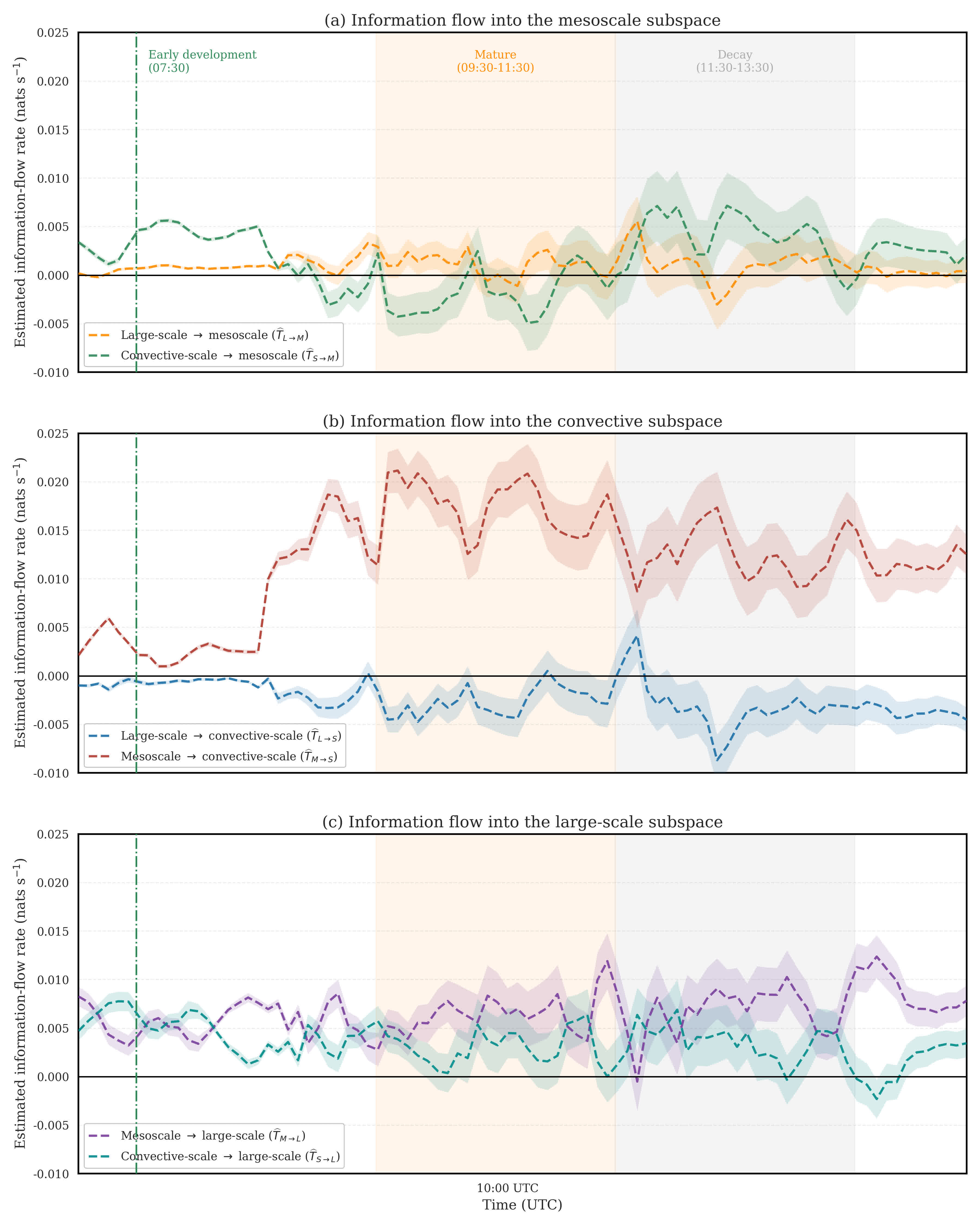}
\caption{Window-local estimates of subspace information flow for the March 2018 squall line. Panels~(a)--(c) show the flows into the mesoscale ($\alpha_M$), convective-scale ($\alpha_S$), and large-scale ($\alpha_L$) subspaces, respectively, from the other two subspaces. Dashed colored curves are the point estimates, and their shaded envelopes show the pointwise two-sided $99\%$ HAC confidence intervals. The vertical line marks 07:30 UTC; shaded regions mark the mature (09:30--11:30 UTC) and decay (11:30--13:30 UTC) intervals.}
\label{fig:squall_if}
\end{figure*}

\begin{figure*}[tp]
\centering
\includegraphics[width=.73\textwidth,height=.73\textheight,keepaspectratio]{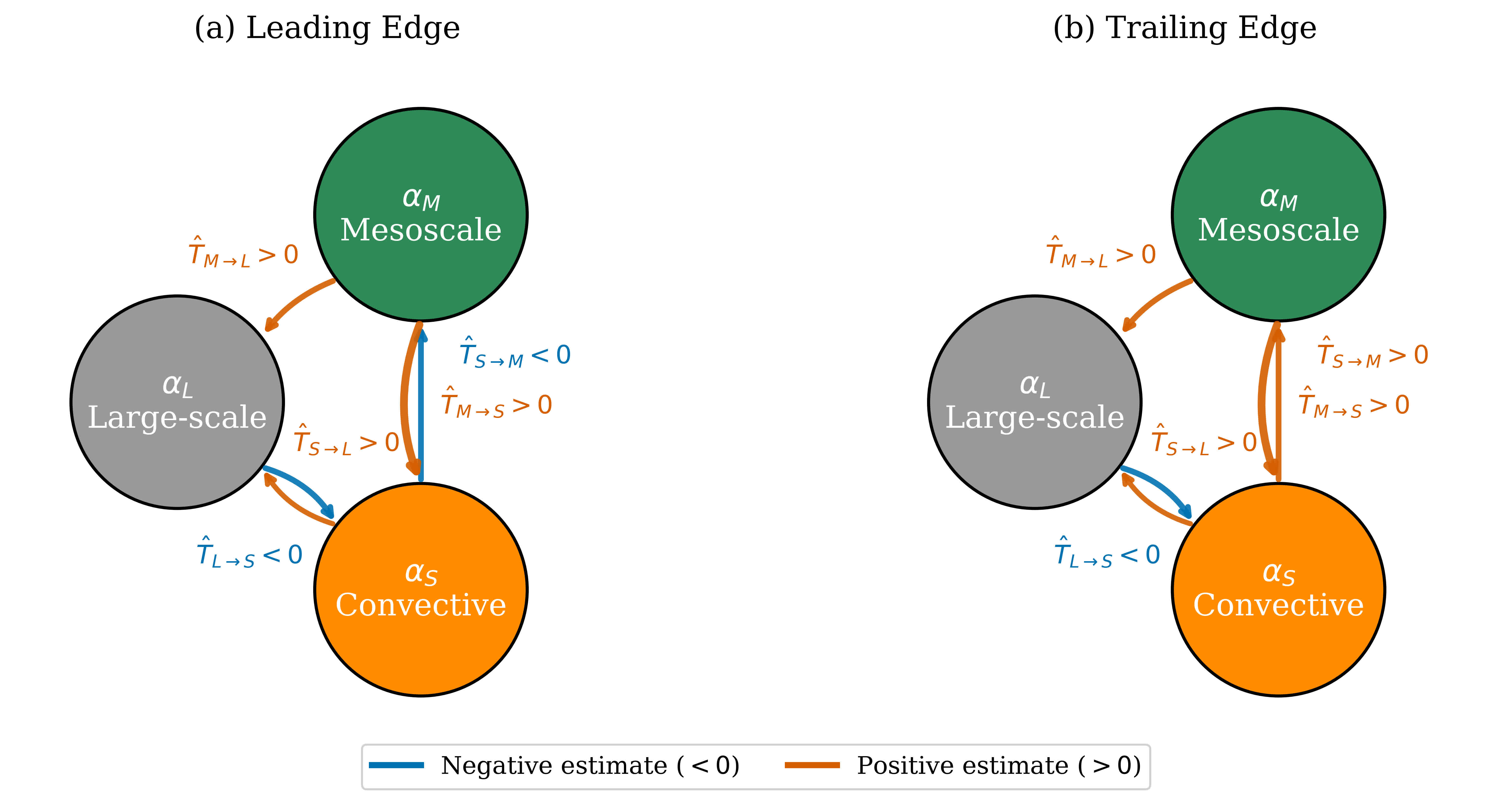}
\caption{Schematic summary of the signed modal information-flow patterns during the passage of (a)~the leading edge and (b)~the trailing edge of the squall line. The nodes are the large-scale ($\alpha_L$), mesoscale ($\alpha_M$), and convective-scale ($\alpha_S$) retained modal subspaces. Orange and blue arrows denote positive and negative estimates, respectively, and only flows whose pointwise $99\%$ HAC intervals exclude zero in the corresponding phase are drawn. The direct large-scale-to-mesoscale link is not shown: it is essentially insignificant throughout and is interpreted as an absent causal link. This diagram summarizes the window-by-window decisions based on Figure~\ref{fig:squall_if}.}
\label{fig:squall_network}
\end{figure*}

Figure~\ref{fig:squall_if} shows the time evolution of the window-local estimates. An information flow, whose confidence intervals contain zero is treated as essentially insignificant, that is, as indicating the absence of a causal link from the source to the target.  The vertical line marks the early-development reference time near 07:30 UTC, and the shaded regions identify the mature (09:30--11:30 UTC) and decay (11:30--13:30 UTC) stages. As the squall line swept eastward across the domain, the mature and decay windows naturally capture the sequential passage of the convective leading edge and the trailing stratiform region, respectively. And the two phases in Figure~\ref{fig:squall_network} are labeled accordingly.

Two findings stand out, and Figure~\ref{fig:squall_network} condenses them into a signed interaction summary for the leading-edge and trailing-edge phases of the line. First, the direct large-scale-to-mesoscale link is absent: the $L\to M$ estimates remain small in magnitude, and their $99\%$ intervals contain zero at almost every window. We therefore consider this link essentially insignificant---that is, the analysis supports no direct causal influence from the large-scale ambient flow onto the mesoscale squall-line structure. This null result is consistent with the multiscale energetic interactions proposed by \cite{Guo2022}, in which the large-scale flow does not transfer energy to the mesoscale directly but only through the convective scale: what appears there as a missing energy route appears here as a missing causal pathway.

Second, and in contrast to the one-way energy route diagnosed by \cite{Guo2022}, the test identifies a sustained oscillatory interaction between the convective and mesoscale subspaces. At the leading edge (Figure~\ref{fig:squall_network}a), the mesoscale-to-convective estimate $\widehat{T}_{M\to S}$ is the dominant positive flow while $\widehat{T}_{S\to M}$ is negative; a sustained positive drive together with a negative return coupling forms, within the retained-modal approximation, an oscillator that can maintain the rapid development and propagation of the convective line. This is consistent with the classical picture in which gust-front lifting and cold-pool dynamics repeatedly trigger new cells at the leading edge while the mesoscale circulation organizes them \cite{Rotunno1988,Weisman2004,Houze2004,Grant2018,Meyer2020}. At the trailing edge (Figure~\ref{fig:squall_network}b), $\widehat{T}_{S\to M}$ turns positive and both couplings weaken, so the oscillatory feedback no longer sustains the line and the convection dissipates into the trailing stratiform region \cite{Houze2004,Schlemmer2014}.

\section{Conclusion and Discussion}
\label{sec:sum}
While the theory of information flow makes causality computable, it is incomplete without a reliable significance test, as a nil information flow rarely appears in realistic computations even in the absence of causality, hence leading to false causal inference. To fill the gap, this study developed a  test for general subspace-wise information flow under a stable linear-Gaussian setting. To summarize, Theorem~\ref{thm1} supplied the asymptotic distribution and variance formula under independent Gaussian pairs; its component-wise version is particularly written out and compared with the available rudimentary formula. For a single stationary trajectory, we provided a practical score-sequence HAC extension that replaces the i.i.d.\ covariance variance by a long-run variance estimate.

The above significance test has been
validated with a variety of benchmark systems which may otherwise result in spurious causal inference. It has also been applied to the study of the dynamics underlying the formation and maintenance of squall line, a devastating meteorological process that is still beyond the capabilities of the state-of-the-art atmospheric forecasting systems. The resulting causal relations among the ambient large-scale circulation, the mesoscale squall line, and the turbulent convective cells show distinct network topologies at the leading and trailing edges: at the leading edge, an intrinsic harmonic-like oscillation exists between the squall line and the turbulence scale windows, while at the trailing edge, this oscillation disappears. More importantly, our significance test unambiguously excludes a causal link from the background circulation to the squall line, which otherwise would not have been excluded if the test were not performed. The nil causality implies, in plain language, that a squall line cannot be born from an ambient flow, and, therefore, there is no storage of predictability within the more predictable large-scale circulation. This is a very important discovery. It tells that, in constructing a  forecasting system for this kind of disastrous processes, we should focus more on the parameterization of the subgrid turbulent processes; a more refined (usually much more expensive)  simulation of the large-scale circulation may not be able to bring about higher predictability.

Two limitations remain. First, the formal theorem is developed for linear dynamics with Gaussian forcing and independent Gaussian pairs. The dependent-time-series route is a practical large-sample extension under working assumptions, not a separate finite-sample theorem for arbitrary serial dependence. Its HAC step targets at the covariance-ratio component; if fitted residuals exhibit serial dependence or the linear Euler model is used only as a misspecified working approximation, a full estimating-equation HAC or sandwich correction would be a more conservative extension. Second, extension to nonlinear regimes relies on local linearity and therefore imposes a trade-off between window length and estimation variance. Consequently, while the method performs reasonably in the Lorenz experiment, reliable inference for strongly nonlinear or non-stationary systems remains challenging. Finite-sample behavior also depends on signal strength, dimensionality, and dependence structure, so additional calibration may still be needed in small samples.

\section*{Statements and Declarations}

\subsection*{Funding}
This study was supported by National Science Foundation of China (Grant \#42230105), by Southern Marine Science and Engineering Guangdong Laboratory (Zhuhai) (\#SML2023SP203, \#313022003, \#313022005), and by Shanghai Institute of Mathematics and Interdisciplinary Sciences (\#SIMIS-ID-2025-CA).

\subsection*{Competing Interests}
The authors declare no competing interests.

\subsection*{Data and Code Availability}
The squall-line dataset is available at \url{https://doi.org/10.5281/zenodo.18446978}. The reproduction code for all numerical experiments is available at \url{https://github.com/BryanHuang66/Significance-test-of-IF}.

\subsection*{Supplementary Information}
Online Resource~1 contains supplementary definitions, proofs, and numerical experiments.

\bibliography{interacttfqsample}

\end{document}